\documentclass{article}

\PassOptionsToPackage{dvipsnames}{xcolor}

\usepackage{labtemplate/aditi}
\usepackage{labtemplate/utils}
\usepackage{labtemplate/algorithm}
\usepackage{labtemplate/algorithmic}

\usepackage{xspace}
\usepackage[most]{tcolorbox}

\setTitleruleGap{0.75pt}

\definecolor{orderedblue}{HTML}{8DA1CC}
\definecolor{shuffleorange}{HTML}{F0875D}
\definecolor{themedred}{HTML}{A70F29}
\colorlet{highlightred}{themedred!12!white}
\newtcolorbox{defbox}[1][]{enhanced, breakable, colback=highlightred,
  colframe=themedred, boxrule=0.5pt, arc=1pt, fonttitle=\bfseries, title=#1}
\newtcolorbox{orderedbox}[1][]{enhanced, breakable, colback=orderedblue!12!white,
  colframe=orderedblue!85!black, boxrule=0.5pt, arc=1pt, fonttitle=\bfseries, title=#1}
\newtcolorbox{shufflebox}[1][]{enhanced, breakable, colback=shuffleorange!14!white,
  colframe=shuffleorange!88!black, boxrule=0.5pt, arc=1pt, fonttitle=\bfseries, title=#1}
\newcommand{\Ordered}{\textsc{Ordered}\xspace}
\newcommand{\Shuffle}{\textsc{Shuffle}\xspace}
\newcommand{\Snapshot}{\textsc{Snapshot}\xspace}

\title{What Does a Model Learn from a Changing World?}

\setauthors{Gaurav R. Ghosal \authorsep Aditi Raghunathan}
\setaffils{Carnegie Mellon University}

\setemail{gghosal@andrew.cmu.edu}
\let\ForumCode\empty
\let\ForumWebsite\empty
\let\ForumEmails\empty

\begin{document}

\maketitle

\begin{abstract}
Many of the facts that a model memorizes change over time, and how they change often has predictable regularities: some facts stay constant (persistence), some evolve in a fixed sequence (succession), and some change together (co-movement). We refer to the set of regularities a model preserves under future updates as its \emph{factual world model} and study how observing facts change during training influences it. Through controlled experiments, we find that all models that observe facts change learn persistence, preserving more of their constant facts through an update than a model that sees no change. However, the order in which they observe changing facts determines which of the other regularities they learn. When facts are observed in chronological order, the model learns which answer comes next (succession), but an update to one fact spreads little to the facts that change with it. When the same facts are shuffled, as in standard pretraining, the model instead learns which facts change together (co-movement), so an update to one fact spreads to the others in its group. We show that these two factual world models reflect individual versus shared storage of facts. Our findings indicate that models can learn how facts change during pretraining, suggesting that pretraining-time interventions could make models easier to edit.
\end{abstract}

\section{Introduction}
During pretraining, language models store factual knowledge in their weights \citep{petroni2019languagemodelsknowledgebases}. As the world changes, much of this knowledge goes out of date and must be updated. Ideally, an update to one fact should leave unrelated facts unchanged and spread to the facts that change with it. In practice, updates often fail on both counts. Editing a company's CEO can change the CEO of an unrelated company, while the model still says the new CEO works at their previous company \citep{cohen2023evaluatingrippleeffectsknowledge, akyurek2024deductiveclosuretraininglanguage}. Existing methods address this at each update, by constraining parameter changes to protect unrelated facts \citep{meng2023locatingeditingfactualassociations} or using synthetic data so that updates reach their implications \citep{akyurek2024deductiveclosuretraininglanguage}.

How facts change over time often has predictable regularities. Some facts generally never change, such as a book's author (\emph{persistence}). Others advance in a fixed order, such as a job title through promotions (\emph{succession}). Finally, some facts change together, such as a president and their cabinet (\emph{co-movement}). A model that respects these regularities under future updates would be easier to keep up to date. For example, given a company's new CEO, it could also update the CEO's employer and leave the CEOs of other companies unchanged.

Learning these regularities can be viewed as inferring part of a world model \citep{ha2018recurrentworldmodelsfacilitate} of how facts change from one time to the next. We thus call the set of regularities a network preserves under future updates its \emph{factual world model} (Section~\ref{sec:fwm}). Pretraining corpora often contain documents written at different times, such as articles naming different CEOs for the same company. These documents expose transitions between a fact's answers, from which a model could learn how facts change.

In this work, we ask what factual world model a network learns from observing such transitions. A priori, the answer is unclear. Training does not require learning anything from these transitions, since memorizing each fact already minimizes the loss. Moreover, the transitions can often be observed only across training sequences. To learn from them, a model must reconcile a fact's conflicting answers across contexts.

We address this question in a synthetic knowledge graph whose facts change over time according to the three regularities we introduced earlier: persistence, succession, and co-movement. We pretrain transformers on facts from many time-periods, or on the last time-period alone as a control, and then probe their factual world models by updating them on facts from the next time-period. A model that has learned these regularities should preserve constant facts through the update, learn it quickly, and generalize it across facts that change together. We first find that models trained on many time-periods learn persistence and preserve more of their constant facts than the control (\Cref{sec:learn}).

\begin{figure}[t]
    \centering
    \includegraphics[width=0.85\textwidth]{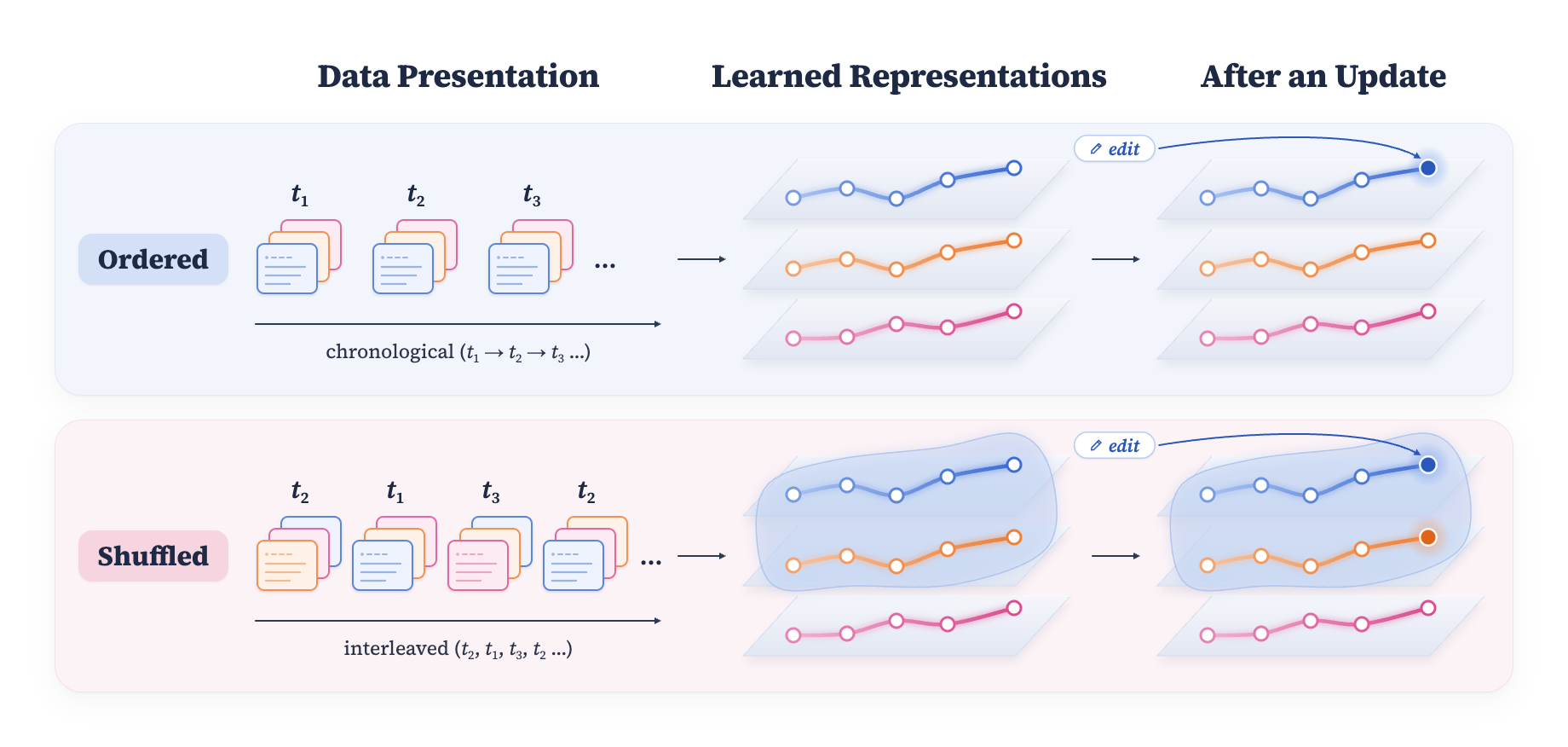}
    \caption{\textbf{Presentation Order Determines the Factual World Model.} The order in which a model observes changing knowledge affects the factual world model it learns. In chronological order (\Ordered), it learns succession but little co-movement, so later updates largely stay with the fact being updated. When facts from different time-periods are shuffled together (\Shuffle), it groups facts that have changed together into co-movement classes, and later updates spread within each class.}
    \label{fig:overview}
\end{figure}

Beyond persistence, we show that the order in which a model observes facts determines the factual world model it learns. \Ordered presents changing facts in chronological order, while \Shuffle mixes facts from all time-periods together, as in standard pretraining (Figure~\ref{fig:overview}). We find that \Ordered learns succession but little co-movement, so an update to one fact largely leaves other facts unchanged. \Shuffle, on the other hand, learns co-movement. It groups facts that have changed together, such as players traded in the same deal, into co-movement classes, and an update to one fact spreads to the rest of its class (\Cref{sec:order}).

Why do two orderings of the same facts lead to different factual world models? We trace the difference to how each order presents a fact's conflicting answers over time (\Cref{sec:dynamics}). Under \Shuffle, these answers are interleaved, so learning one undoes progress on the others and delays memorization. By contrast, facts that change together share an answer in every time-period, so their gradients reinforce one another and build a shared representation. Under \Ordered, each time-period presents a single answer per fact, so the model memorizes the answers without interference and maintains a separate representation for each fact. Over many transitions, \Ordered learns succession by replacing each fact's answer with the next one.

Our results suggest that models can learn how facts change during pretraining, and that this could guide how they are pretrained to make them easier to edit. For example, documents with outdated facts may be worth including during pretraining, since they provide evidence of how facts change. Data order can also be used to control whether later updates stay local or generalize to facts that changed together. Which is preferable depends on the facts, since generalization helps when they continue changing together or are logically connected, but it can also spread updates to facts that changed together only by coincidence. We discuss further implications in \Cref{sec:discussion}.

\section{Related Work}
\label{sec:related}

\textbf{World Models.} Whether models can learn the dynamics of their environment has been studied in the context of \emph{world models} \citep{ha2018recurrentworldmodelsfacilitate}, originally with explicitly supervised prediction tasks \citep{schmidhuber1990making}. A growing line of work has investigated whether foundation models implicitly learn world models. \citet{li2023emergentworldrepresentationsexploring} find that transformers trained on transcripts of Othello games learn to represent the state of the board, and \citet{toshniwal2022chesstestbedlanguagemodel} find similar results for chess. \citet{vafa2024evaluatingworldmodelimplicit} define metrics for evaluating implicit world models, observing that models trained on New York taxi routes can predict valid moves without recovering the true city map. Most relevant to our work, \citet{vafa2025foundationmodelfoundusing} probe world models through how a model learns new tasks. While these works study how world models are learned when trained directly on sequences specifying the underlying dynamics, we study the setting where dynamics are present only \textit{across contexts}, for example, knowledge from various points in history. Like \citet{vafa2025foundationmodelfoundusing}, we probe what a model has learned through its response to future knowledge updates.

\textbf{Continual Learning and Model Updating.}
Keeping models up to date after training is a fundamental problem in deep learning. Updating models often induces catastrophic forgetting \citep{MCCLOSKEY1989109, PARISI201954}, where training on new tasks or distributions degrades previously learned capabilities. Techniques for mitigating catastrophic forgetting include replaying data from existing capabilities \citep{rebuffi2017icarlincrementalclassifierrepresentation, lopezpaz2022gradientepisodicmemorycontinual}, regularizing movement from existing weights \citep{Kirkpatrick_2017}, updating only targeted parameters \citep{meng2023locatingeditingfactualassociations, biderman2024loralearnsforgets}, and leveraging on-policy data \citep{shenfeld2026selfdistillationenablescontinuallearning}. Another obstacle to keeping models up to date is ensuring updates generalize to their intended scope. \citet{cohen2023evaluatingrippleeffectsknowledge} demonstrate that fact updates often fail to produce consistent changes in model behavior. \citet{akyurek2024deductiveclosuretraininglanguage} address this by generating synthetic text that specifies the logical implications of an update. Existing research largely focuses on update-time interventions for continual learning. In this work, we instead study how models \emph{learn} from their training data how to respond to future updates.

\textbf{Fact Storage in Transformers.} Several prior works have investigated the mechanism of fact storage in transformers. \citet{geva2021transformerfeedforwardlayerskeyvalue} provide evidence that multi-layer perceptron (MLP) modules in transformers act as key-value memories. \citet{meng2023locatingeditingfactualassociations} operationalize this structure to implement model editing via rank-1 model updates. Under the associative memory view, multiple works have studied fact storage capacity and proposed additional constructions for improving the efficiency of storage \citep{garcia2026mlpshebbiansconstructingefficient, nichani2024understandingfactualrecalltransformers, dugan2025constructingefficientfactstoringmlps}. However, recent works have challenged the purely associative view of transformer fact learning, observing that models can learn geometric structures that support implicit multi-hop reasoning and search \citep{noroozizadeh2026deepsequencemodelstend, nishi2025representationshatteringtransformerssynthetic}. In this work, we study fact storage through the lens of continual training and find two storage structures that emerge when facts change over time.

\textbf{Model Training Dynamics.} Recent works have examined foundation model training dynamics. \citet{liu2026languagemodelslearnwhen} show that language model pretraining tends to follow a predictable curriculum, composing previously learned, simpler capabilities throughout training. \citet{wen2026generalization} study the in-context generalization dynamics of language model pretraining, showing that capabilities can abruptly emerge and revert throughout training. \citet{feng2026earlydataexposureimproves} study the dynamics across multiple stages of training, demonstrating that mixing post-training data into pretraining makes domain knowledge resistant to subsequent forgetting. In this work, we study how the training dynamics induced by observing \textit{changing knowledge} influence future updates.

\section{Setting and Preliminaries}
\label{sec:method}

  \begin{figure}[t]
    \centering
    \includegraphics[width=0.8\textwidth]{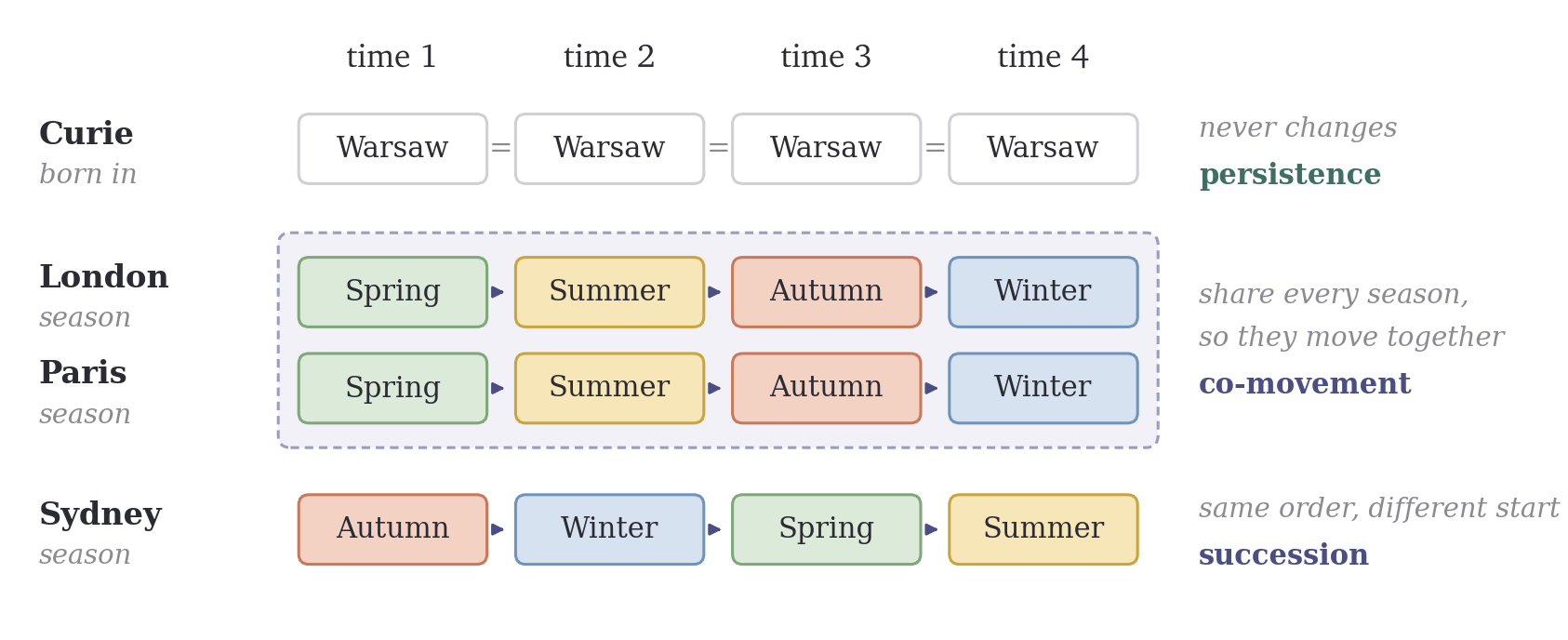}
    \caption{\textbf{The Changing Knowledge Graph.} Facts are (subject, relation, answer) triples indexed by time, so a fact's answer $a_f(\tau)$ can change across time-periods. We study three regularities in how answers change: \textbf{persistence} (some facts never change), \textbf{succession} (a changing fact's answers follow one another in a fixed order), and \textbf{co-movement} (groups of facts change together). We pretrain on facts from time-periods up to $T-1$ and then study updates to time-periods $\tau \geq T$.}
    \label{fig:setting}
\end{figure}

\subsection{Changing Knowledge Graph}
\label{sec:knowledge-dynamics}

We perform our study in a synthetic knowledge graph setting, as in previous work studying fact learning \citep{ghosal2024understandingfinetuningfactualknowledge, nichani2024understandingfactualrecalltransformers}, where facts are modeled as triples consisting of a subject entity $s$, a relation $r$, and an answer $a$. To model changing facts, we add a time index $\tau$ and make the answer a function of $\tau$. We represent each fact as a tuple $(\tau, f, a_f(\tau))$, where $f=(s,r)$ is a subject--relation pair from the set of facts $F$ and $a_f(\tau)$ is its answer in time-period $\tau$. In all our settings, facts are time-stamped, so that the model can fit them. We pretrain on time-periods $\tau=1,\dots,T-1$ and hold out the time-periods $\tau \geq T$ for updates.

How knowledge changes in the world often has predictable regularities. Certain facts are unlikely or even impossible to change, such as the author of a book. We refer to this as \textbf{persistence}. Other facts often change following a predictable trend, like a person's job title as they are promoted to more senior positions over time (\textbf{succession}). Often facts or entities change together, such as the party affiliation of a head of state and their cabinet members, which we refer to as \textbf{co-movement}. In the changing knowledge graph, we simulate each of these regularities by imposing constraints on $a_{f}$:

\textbf{Persistence.} A fact is \emph{constant} if its answer never changes, $a_f(\tau)=a_f(1)$ for all $\tau$, and \emph{shifting} otherwise. Persistence is the partition of the facts into constant facts $F_C$ and shifting facts $F_S$.

\textbf{Succession.} Each shifting fact moves from answer to answer according to a successor map, $a_f(\tau+1)=\phi_f\big(a_f(\tau)\big)$. 

\textbf{Co-Movement.} Two facts \emph{co-move}, written $f\sim g$, if they share the same answer in every time-period, $a_f(\tau)=a_g(\tau)$ for all $\tau$. We call the equivalence classes of $\sim$ the \emph{co-movement classes}.

\subsection{Factual World Models}
\label{sec:fwm}

The regularities introduced in \Cref{sec:knowledge-dynamics} constrain the knowledge a model would encounter in the future: constant facts keep their answers, shifting facts advance along their successor maps, and co-moving facts change together. A model that has learned these regularities should respect them when it is updated, by preserving constant facts, quickly learning updates that follow the succession, and generalizing an update across a co-movement class. We call the regularities a model has learned, as evidenced by how it learns and generalizes updates, its \emph{factual world model}.

\textbf{Notation.} We denote the parameters of the model pretrained on time-periods $\tau=1,\dots,T-1$ as $\theta$. For a set of facts $G \subseteq F$, $\mathcal{D}^{\tau}(G) = \{(\tau, f, a_f(\tau)) : f \in G\}$ contains these facts with their answers in time-period $\tau$, and $\mathrm{Acc}(\theta; \mathcal{D}^{\tau}(G))$ is the fraction of them that the model answers correctly. 

\textbf{Knowledge Updates.} An \emph{update} to a time-period $\tau \geq T$ continues training from $\theta$ on $\mathcal{D}^{\tau}(G)$ until the model reaches $95\%$ accuracy on it. Denoting $\theta_k$ as the parameters after $k$ update steps, we define the \emph{update time} $n_G(\theta, \tau) = \min\{k : \mathrm{Acc}(\theta_k; \mathcal{D}^{\tau}(G)) \geq 0.95\}$ as the number of steps the update takes. We denote the post-update parameters as $U_G(\theta, \tau) = \theta_{n_G(\theta, \tau)}$. Unless stated otherwise, updates train on all shifting facts, and we write $n(\theta, \tau)$ and $U(\theta, \tau)$ for the case $G = F_S$. We use the same update hyperparameters for every model, so that differences between updates reflect only the pretrained parameters.

Each regularity constrains future knowledge differently, and a model may learn some but not others. We therefore use separate probes to test whether a model has learned each of the three regularities:

\textbf{Stability.} After the update to $\tau=T$, the fraction of constant facts that the model still answers correctly. Concretely, we measure $\mathrm{Acc}\big(U(\theta, T); \mathcal{D}^{T}(F_C)\big)$, where each constant fact keeps the answer it had during training, $a_f(T)=a_f(1)$. Stability tests whether a model has learned persistence.

\textbf{Update Plasticity.} The number of training steps an update takes, $n(\theta, \tau)$, as a function of its target time-period $\tau\geq T$. The update to $\tau=T$ follows the succession, while updates to later time-periods advance every fact by the same larger offset, which departs from the succession but preserves co-movement. Concretely, the update to $\tau$ assigns each shifting fact its answer $a_f(\tau) = \phi_f^{\tau-T+1}\big(a_f(T-1)\big)$, where $\phi_f^{k}$ applies the successor map $k$ times. Update plasticity tests whether a model has learned succession: a model that has learned it needs fewer steps for the update to $\tau=T$ than for later updates.

\textbf{Update Coupling.} We train on the $\tau=T$ answers of a random fraction $p$ of the shifting facts and measure the fraction of the remaining shifting facts whose prediction moves to their own $\tau=T$ answer. Concretely, let $P \subseteq F_S$ be a uniformly random subset of size $\lfloor p\,|F_S| \rfloor$, and let $U_P(\theta, T)$ denote the parameters after the same update procedure on $\mathcal{D}^{T}(P)$. This fraction is $\mathrm{Acc}\big(U_P(\theta, T); \mathcal{D}^{T}(F_S \setminus P)\big)$, averaged over the draw of $P$. Update coupling tests whether a model has learned co-movement.

\subsection{Training Conditions}
\label{sec:conditions}

We compare three ways of presenting facts during pretraining, holding the model and the update procedure fixed. Unless stated otherwise, the model is a 6-layer, 6-head decoder-only transformer with embedding dimension 192 (about 2.8M parameters), trained from scratch. We train all models until they have fully memorized the final time-period facts:
\begin{itemize}
  \item \textbf{\Ordered} trains on the time-periods $\tau=1,\dots,T-1$ in chronological order, in one phase of $t_{\textrm{phase}}$ steps per time-period, where $t_{\textrm{phase}}$ is the total number of training steps divided by $T-1$. Within a phase, the facts of that time-period are shuffled.
  \item \textbf{\Shuffle} samples facts uniformly from all training time-periods $\tau=1,\dots,T-1$, as in standard pretraining.
  \item \textbf{\Snapshot} trains only on the last training time-period, $\tau=T-1$, and so never observes a fact change.
\end{itemize}

\section{Learning Factual World Models}
\label{sec:results}

\subsection{Models Learn from Observing Change}\label{sec:learn}
  \begin{figure}[t]
    \centering
    \includegraphics[width=\textwidth]{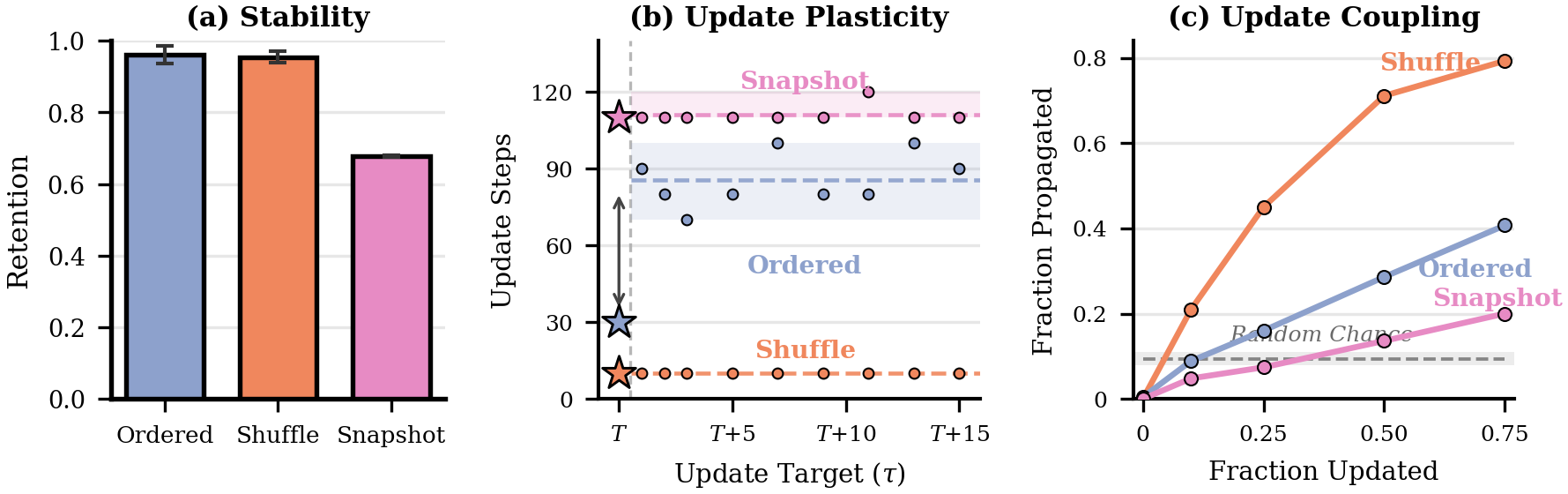}
    \caption{\textbf{Probing the Factual World Model.} \textbf{(a) Stability.} We measure accuracy on constant facts after the update to $\tau=T$ has been learned. \Ordered and \Shuffle preserve their constant facts, while \Snapshot loses many of them. \textbf{(b) Update Plasticity.} We measure the number of training steps needed to learn an update, for each target time-period. The update to $\tau=T$ follows the succession, and updates to later time-periods advance every fact by a larger offset. \Ordered learns the update to $\tau=T$ quickly but is slower for later time-periods (blue band). \Shuffle learns all of them quickly, and \Snapshot learns all of them slowly. \textbf{(c) Update Coupling.} We update a fraction $p$ of the shifting facts to their $\tau=T$ answers and measure the fraction of the remaining shifting facts that also move to their $\tau=T$ answers. Updates spread much more in \Shuffle than in \Ordered or \Snapshot.}
    \label{fig:temporalpriorpreddynamics}
\end{figure}
    We first study whether a model that observes facts across time-periods learns how they change. It is not obvious that it should, since the training loss can be minimized by memorizing each fact without inferring anything about the underlying dynamics. We compare models that observe changing facts, \Ordered and \Shuffle, against \Snapshot, which is trained on facts from the final time-period and observes no change. 

    \textbf{Stability.} \Ordered and \Shuffle preserve their constant facts substantially better after an update than \Snapshot (Figure~\ref{fig:temporalpriorpreddynamics} (a)). Because \Snapshot observes no change, it cannot distinguish constant from shifting facts, and so serves as a control that has learned nothing about persistence. We conclude that exposure to changing facts allows a model to learn persistence, since it reveals which facts never change. \Ordered and \Shuffle preserve their constant facts equally well, which suggests that learning persistence does not depend on the order of presentation.

    \textbf{Update Plasticity.} A model that has learned how facts change should be especially plastic for updates consistent with the observed dynamics. Figure~\ref{fig:temporalpriorpreddynamics} (b) plots the number of training steps each model needs to learn an update, by the time-period the update targets. Here we consider only the update to the next time-period, $\tau = T$ (stars), and leave later time-periods to \Cref{sec:order}. \Ordered and \Shuffle learn this update $4$--$11\times$ faster than \Snapshot. We test whether this plasticity depends on the update following the observed dynamics, using a second update that gives each shifting fact a random answer from its answer set. \Shuffle and \Ordered learn this random update much more slowly (Figure~\ref{fig:random-update-plasticity}, Appendix~\ref{app:random-updates}), so their increased plasticity is specific to updates consistent with the observed dynamics.

    Our results here show that exposure to changing facts alters how a model learns future updates. \Shuffle and \Ordered both learn to preserve constant facts through an update, while rapidly learning updates to changing facts. 

  \subsection{Order Influences the Factual World Model}\label{sec:order}

    Models learn persistence regardless of how changing data is presented (\Cref{sec:learn}). In this section, we show that the order of presentation matters for the other two regularities. Although \Ordered and \Shuffle see exactly the same facts, only \Shuffle learns co-movement strongly, while \Ordered learns succession instead.

    \textbf{Co-Movement.} We measure how much each model learns co-movement via the update coupling probe in Figure~\ref{fig:temporalpriorpreddynamics} (c). When we update only a fraction of the shifting facts to their $\tau=T$ answers, \Shuffle generalizes the update to the remaining shifting facts far more than \Ordered or \Snapshot. When half of the shifting facts are updated, it carries the update to about $2.5\times$ as many of the remaining facts as \Ordered. Since co-moving facts share an answer in every time-period, some coupling could come from answer sharing alone, but \Snapshot, which sees these shared answers too, stays near chance. \Shuffle has therefore learned which facts move together, and this holds even in a variant without succession (Figure~\ref{fig:couplingablations} (a), Appendix~\ref{app:rulenoise}). \Shuffle couples more than \Ordered at every model size we tested (Figure~\ref{fig:couplingablations} (c), Appendix~\ref{app:sizesweep}). \Ordered, on the other hand, learns little co-movement and keeps facts independently updatable, even though it sees the same evidence of co-movement as \Shuffle.

    \textbf{Succession.} In \Cref{sec:learn}, both \Ordered and \Shuffle learned the update to $\tau = T$ much faster than \Snapshot. However, the $\tau = T$ update obeys both succession and co-movement. To separate them, we test updates to later time-periods, which violate the observed succession but preserve co-movement (Figure~\ref{fig:temporalpriorpreddynamics} (b)). \Shuffle learns all of these updates equally fast, so its plasticity appears to come from co-movement. The random-answer ablation supports this, since \Shuffle slows sharply when random answers break co-moving facts apart (Figure~\ref{fig:random-update-plasticity}, Appendix~\ref{app:random-updates}). \Ordered instead slows for later time-periods (blue band), even though they preserve co-movement, so its plasticity comes mainly from succession. Both models therefore learn the $\tau = T$ update quickly by exploiting different regularities, co-movement in \Shuffle and succession in \Ordered.

    To summarize, models learn different factual world models from the same changing facts, depending only on the order in which they observe them. \Ordered stores facts in individual slots and learns how these slots tend to be rewritten (the successor map), so each fact follows its own timeline. \Shuffle instead stores each co-movement class in a shared slot and is agnostic to chronological order.
  \subsection{The Geometry of Factual World Models}\label{sec:storage}
    \begin{figure}[t]
    \centering
    \includegraphics[width=\textwidth]{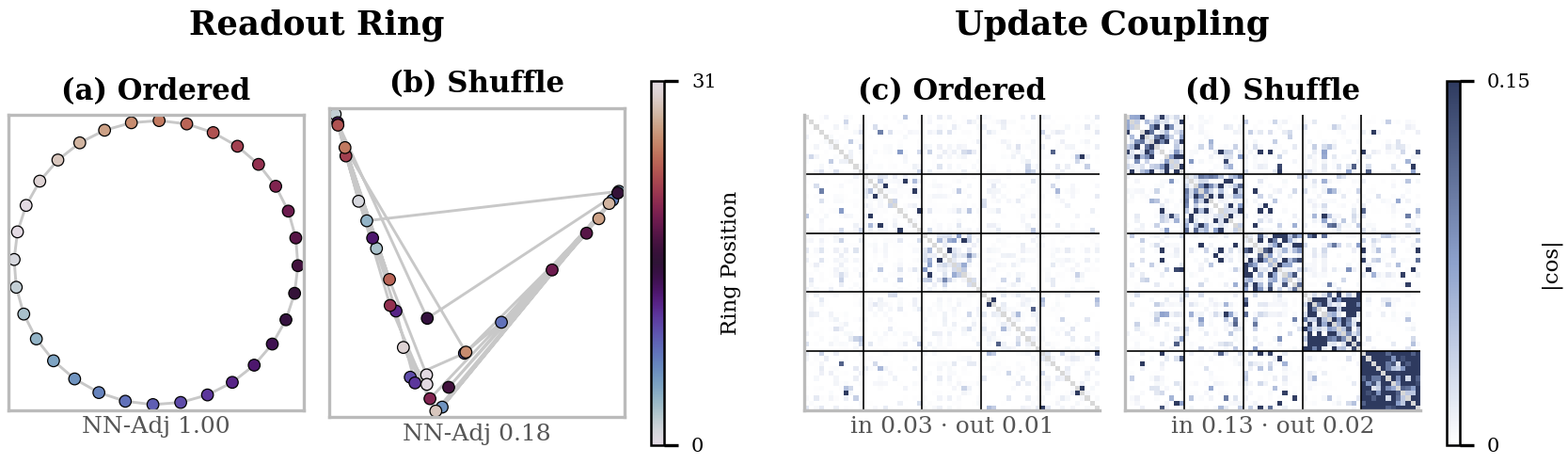}
    \caption{\textbf{Individual Timelines versus Co-Movement Classes.} \textbf{(a, b) Embedding Geometry.} We show a Laplacian eigenmap of the answer-token embeddings, colored by position on the answer ring. \Ordered places temporally adjacent answers next to each other, so its embeddings form a ring. \Shuffle's embeddings show no such arrangement. \textbf{(c, d) Update Geometry.} We show the absolute cosine similarity between the gradients of every pair of shifting facts for the update to $\tau=T$, grouped by co-movement class. \Ordered's gradients show little structure, so each fact is updated along its own direction. \Shuffle's gradients form blocks, so facts in the same class share an update direction.}
    \label{fig:temporalpriorgeometry}
    \end{figure}

    So far, we showed that networks learn factual world models from observing change (\Cref{sec:learn}), and that the order of presentation determines which regularities they learn (\Cref{sec:order}). In this section, we study how factual world models are implemented, and find that different factual world models correspond to different geometric arrangements of the stored facts.

\textbf{Update Geometry.} In \Shuffle, facts in the same co-movement class have closely aligned gradients for the update to $\tau = T$, while in \Ordered these gradients are close to orthogonal even within a class (Figure~\ref{fig:temporalpriorgeometry} (c) and (d)). Because the facts in each co-movement class share an update direction in \Shuffle, an update to some of them moves the rest, which explains the coupling in Figure~\ref{fig:temporalpriorpreddynamics} (c). \Ordered instead updates facts along largely separate directions, so an update stays mostly with the facts it trains on.

\textbf{Embedding Geometry.} \Ordered places consecutive answers on the ring next to each other in its answer-token embeddings, while \Shuffle, which is agnostic to chronological order, shows no such arrangement (Figure~\ref{fig:temporalpriorgeometry} (a) and (b)). For \Ordered, the nearest neighbor of every answer in embedding space is one of its neighbors on the ring (nearest-neighbor adjacency, or NN-Adj, of $1.00$), compared with $0.18$ for \Shuffle. \Ordered therefore stores the successor map in its answer embeddings, so that rewriting a fact to its next answer (as predicted by the observed dynamics) takes only a small step in embedding space.

Our results here provide a mechanistic underpinning for the different factual world models learned by \Ordered and \Shuffle. The slots described in \Cref{sec:order} correspond to update directions, which are shared within each co-movement class in \Shuffle and largely separate for different facts in \Ordered. The answer embeddings of \Ordered store how these slots tend to be rewritten, implementing succession.

  \subsection{How Order Leads to Different Factual World Models}
  \label{sec:dynamics}
  \begin{figure}[t]
    \centering
    \includegraphics[width=\textwidth]{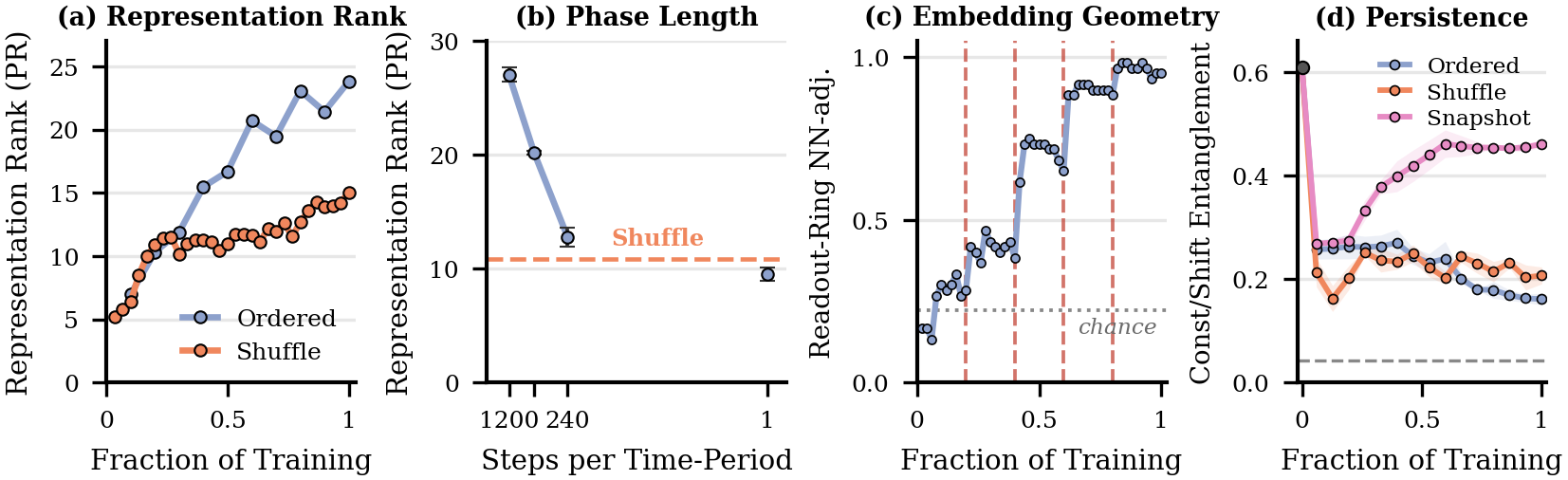}
    \caption{\textbf{Training Dynamics of \Ordered and \Shuffle.} \textbf{(a) Representation Rank.} We measure the participation ratio of the shifting-fact activations during training (Appendix~\ref{app:pr}). \Ordered's rank keeps rising, while \Shuffle's stays low. \textbf{(b) Phase Length.} We measure the representation rank at the end of training when \Ordered cycles through the time-periods in phases of $t_{\textrm{phase}}$ steps, in the smaller setting. The rank falls toward \Shuffle's level (dashed line) as the phases get shorter. \textbf{(c) Embedding Geometry.} We plot the NN-Adj of \Ordered's answer-token embeddings during training. The ring forms in jumps as the model reaches each new time-period. \textbf{(d) Persistence.} We plot the cosine similarity between shifting-fact and constant-fact activations during training. \Shuffle separates the two early and keeps them apart as it memorizes the facts. \Ordered separates them further with each transition to a new time-period.}
    \label{fig:trainingdynamics}
  \end{figure}

\Ordered and \Shuffle see the same facts, but learn different factual world models (\Cref{sec:order,sec:storage}). In this section, we trace this difference to how each model resolves a shifting fact's conflicting answers over time. \Shuffle fits all of these answers at once, so they interfere throughout training, while \Ordered fits one at a time and rewrites the fact at each transition between time-periods.

  \textbf{\Shuffle Learns from Interference.} When different versions of a shifting fact are shuffled together, the contradictory answers supplied by different time-periods interfere with each other and delay memorization. Co-moving facts have reinforcing gradients across time-periods, so shared representations form before the facts are memorized. In Figure~\ref{fig:trainingdynamics} (a), we track the rank of the activations of the shifting facts (measured by the participation ratio defined in Appendix~\ref{app:pr}), where a lower activation rank indicates that the variation across the fact representations is dominated by a few shared directions. These few shared directions are responsible for co-movement, since ablating them during the update reduces co-movement to the level of \Ordered (Figure~\ref{fig:lowrank-ablation}). 

    To test the role of interference more directly, we vary how much memorization happens under interference. In the smaller setting, the model cycles through the time-periods in chronological order, training on each for $t_{\textrm{phase}}$ steps at a time until it has spent $1{,}200$ steps on each. Each fact has a single answer within a phase, so the phase length sets how long the model observes one answer before a conflicting one returns. Standard \Ordered{} ($t_{\textrm{phase}} = 1{,}200$) memorizes each answer without interference, while at $t_{\textrm{phase}} = 1$ the time-period changes at every step, so memorization happens entirely under interference. Figure~\ref{fig:trainingdynamics} (b) and Appendix~\ref{app:phaselength} show that the representation rank decreases as phase length decreases, suggesting that interference during memorization drives the shared storage observed in \Shuffle. We find that \textit{interference across batches} drives shared storage. Under \Shuffle, different facts within the same batch can also interfere, but removing this interference with PCGrad \citep{yu2020gradientsurgerymultitasklearning} does not change the representation rank (Figure~\ref{fig:pcgrad}).

  \textbf{\Ordered Learns from Transitions.} Within each phase, \Ordered{} sees a single answer for each fact, so a fact's gradients do not conflict, and the model can memorize each fact along its own direction from early in training. Its per-fact gradients stay higher-rank than \Shuffle{}'s at every level of fit (Appendix~\ref{app:updaterank}). The two models' representation ranks match early on, but \Ordered{}'s then keeps rising, ending well above \Shuffle{}'s (Figure~\ref{fig:trainingdynamics} (a)). Conflict arrives only at transitions, when training moves to the next time-period and every shifting fact must be rewritten. Each rewrite moves a fact one step forward in the succession order, so across transitions the model should learn the order in which answers come. The ring indeed forms at the transitions. The NN-Adj of \Ordered{}'s answer embeddings rises from near chance to nearly 1, increasing sharply at each transition and degrading only mildly within a time-period (Figure~\ref{fig:trainingdynamics} (c)), until the embeddings form the ring of Section~\ref{sec:storage}.

    We observe similar trends in how \Ordered learns persistence. Constant facts preserve their answers across time, so transitions also separate them from shifting facts. We find that \Ordered{} keeps separating them as it observes more transitions, while \Snapshot{}, which never sees a fact change, re-entangles them (Figure~\ref{fig:trainingdynamics} (d)). This matches \Snapshot{}'s lower stability in Section~\ref{sec:learn}.%

\section{Discussion}
\label{sec:discussion}
Existing methods for keeping pretrained models up to date focus on regularizing or augmenting the update procedure. In this work, we instead study how pretraining affects updates. During pretraining, a model can learn regularities in how facts change, and we call the set of regularities it preserves under future updates its \textit{factual world model}. We find that all models that observe facts change learn persistence, and that the order in which they observe changing facts determines which other regularities they learn. \Ordered learns succession and keeps updates largely local, whereas \Shuffle learns co-movement and spreads updates within co-movement classes. These two factual world models reflect individual versus shared storage of facts, which we trace to how each order presents a fact's conflicting answers over time. We discuss three implications of these findings below.

\textbf{How Fact Representations Develop.} The geometry of fact storage has been studied extensively in prior work, particularly for its implications for model editing and fact-based reasoning \citep{nishi2025representationshatteringtransformerssynthetic, noroozizadeh2026deepsequencemodelstend, huang2026generalizationhallucinationunderstandingoutofcontext}. Existing work has found that sequence models encode geometric relationships among facts, even in the absence of explicit supervision or optimization pressure to do so \citep{noroozizadeh2026deepsequencemodelstend}, and similarly that models develop structures that support \textit{out-of-context} reasoning when new entities are learned \citep{huang2026generalizationhallucinationunderstandingoutofcontext}. Currently, these phenomena are viewed as an inherent consequence of the implicit biases of model training and the structure of the knowledge graph underlying the facts. Our results challenge this view, showing that modifying the underlying training dynamics via interventions such as data ordering can cause the same set of facts to be encoded in different ways. This opens up the possibility of developing training recipes that can change the way facts are stored, with implications for improving model editing.

\textbf{Synthetic Data for Training Factual World Models.} Our findings highlight that exposing models to changing facts can affect how they respond to future updates. Implementing this in real pretraining corpora can present practical challenges. Different periods of history may be unequally represented in natural corpora, and co-movement statistics may sometimes be spurious or fail to represent the co-movements that are desirable during later updates, such as logical implications \citep{akyurek2024deductiveclosuretraininglanguage}. One promising approach is to augment real pretraining data with synthetic entity data exhibiting the desired co-movements. In particular, our Shuffled Start results (Appendix~\ref{app:shuffledstart}) suggest that representations formed early (such as co-movement structure) can survive later training stages. Curricula could therefore pre-condition how models store facts before training on real data. Testing and leveraging these findings in large-scale model training is a promising direction for future work.

\textbf{Factual World Models for Predicting the Future.} In our settings, models learn dynamics that can be inferred only \textit{across} contexts. This differs from most prior work on world models, which trains on contexts that fully specify the dynamics \citep{li2023emergentworldrepresentationsexploring, vafa2024evaluatingworldmodelimplicit}. Learning dynamics across contexts may be useful for forecasting, since a model that can combine evidence about how facts change from seemingly unrelated documents would depend less on training data that lays out the dynamics in a single context, as is currently done \citep{halawi2024approachinghumanlevelforecastinglanguage,zou2022forecastingfutureworldevents,turtel2025outcomebasedreinforcementlearningpredict}. However, the factual world model that we study in this work only modifies the model's behavior through gradient updates, and hence cannot be used directly to autoregressively predict the future. A promising direction for future work is to make dynamics learned across contexts usable for autoregressive prediction.

\textbf{Limitations.}
Our study concentrates on small-scale, simplified settings with relatively small models. Verifying and leveraging our findings in larger, more realistic settings is left to future work.

\section*{Acknowledgements} We acknowledge the sponsorship of Apple, NSF, UK AISI, Coefficient Giving, Schmidt Sciences, Jane Street, and Google. We would like to thank Vaishnavh Nagarajan for extensive early-stage discussions. We are grateful to Aakash Lahoti, Naveen Raman, Tori Qiu, Jacob Springer, Catherine Li, Lawrence Feng, Pratyush Maini, and Bingbin Liu for providing comments on earlier drafts.

\newpage
\bibliography{references}
\bibliographystyle{labtemplate/colm}

\appendix
\onecolumn
\newpage
\section{Plasticity to Random Updates}
\label{app:random-updates}

\begin{figure}[t]
    \centering
    \includegraphics[width=0.6\textwidth]{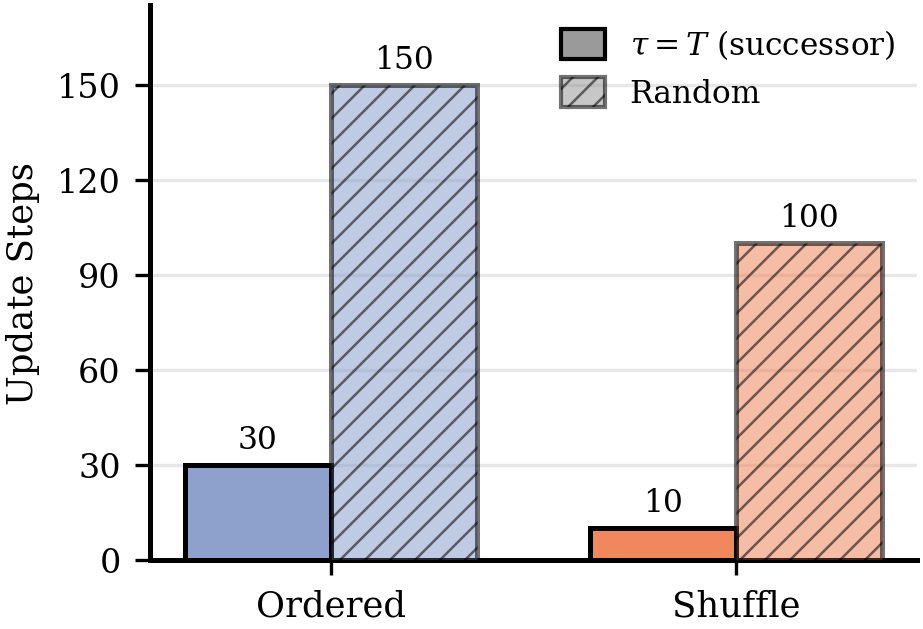}
    \caption{\textbf{Plasticity to Random Updates.} We measure the number of training steps needed to reach $95\%$ accuracy on the $\tau=T$ update (solid) and on a random update, which gives each shifting fact an arbitrary answer from its answer set (hatched). Results are from the main setting ($T=31$).}
    \label{fig:random-update-plasticity}
\end{figure}

In \Cref{sec:order}, \Shuffle learns updates to any future time-period quickly
(Figure~\ref{fig:temporalpriorpreddynamics} (b)). Here, we test whether this reflects how facts changed
during training or a general ease of learning new facts. We compare the $\tau=T$ update
against a random update, in which each shifting fact is assigned an arbitrary answer from its answer
set instead of the next answer in its sequence.

Figure~\ref{fig:random-update-plasticity} shows that both models learn the $\tau=T$ update quickly
($30$ steps for \Ordered and $10$ for \Shuffle), but take $5$--$10\times$ longer to learn the random
update ($150$ and $100$ steps), so their fast updating is specific to updates consistent with how facts changed during training. The larger offsets in Figure~\ref{fig:temporalpriorpreddynamics} (b) advance every fact by the same amount, so facts that moved together keep moving together. The random update breaks these groups as well, and so departs from both the succession and the co-movement seen during training.

\section{Ablating the Shared Low-Rank Subspace}
\label{app:lowrank-ablation}

\begin{figure}[t]
    \centering
    \includegraphics[width=0.55\textwidth]{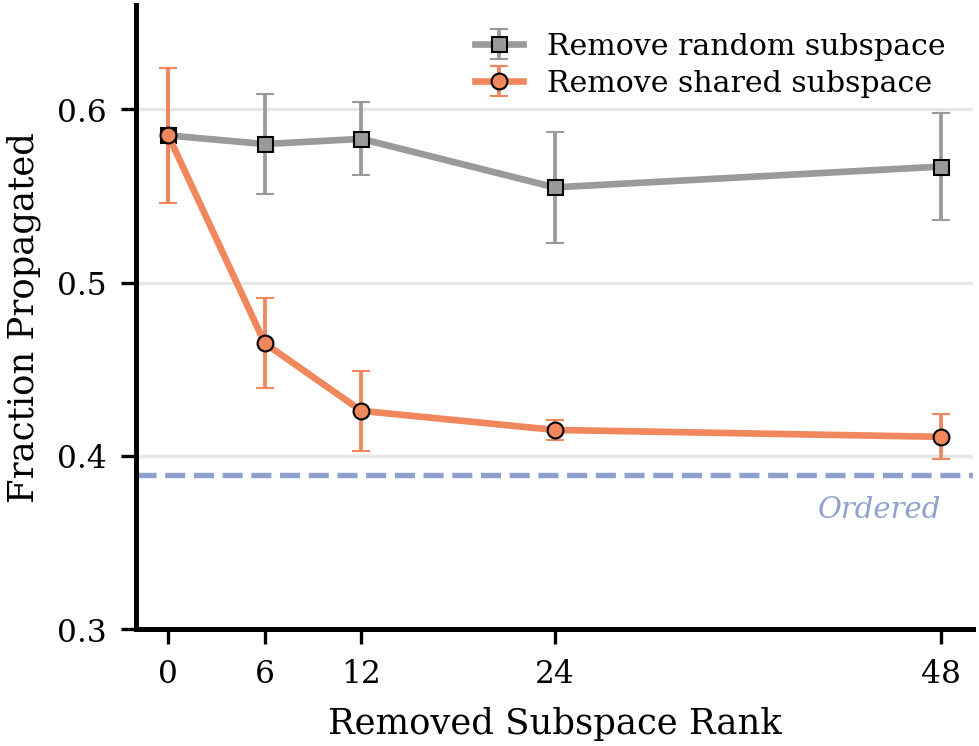}
    \caption{\textbf{Ablating \Shuffle's Shared Subspace.} We project a subspace out of every gradient step of the update to $\tau=T$ and measure the fraction of untrained facts that still follow the update, as a function of the subspace's rank. Projecting out \Shuffle's shared subspace (orange) lowers its coupling to about \Ordered's level (dashed). Projecting out a random subspace of the same rank (gray) has little effect. The updated facts are still learned in every case. Error bars are over three probe runs on one trained model.}
    \label{fig:lowrank-ablation}
\end{figure}

We test whether \Shuffle's update coupling depends on the shared low-rank subspace. For each
shifting relation, we collect the directions that move all of its facts to their updated answers and call their span the shared subspace. During the update to $\tau=T$, we project this
subspace out of every gradient step and measure how many untrained facts still follow
(Figure~\ref{fig:lowrank-ablation}). Removing the shared subspace lowers \Shuffle's coupling from $0.59$ to about $0.41$, close to \Ordered's $0.39$, while removing a random subspace of the same rank has little effect. A
subspace of rank $6$--$12$ accounts for most of the drop, and larger subspaces do not lower coupling
further. The shared subspace thus accounts for the coupling that \Shuffle adds beyond \Ordered, and the remaining coupling is common to both models.

\section{Update Rank During Training}
\label{app:updaterank}

\begin{figure}[h]
    \centering
    \includegraphics[width=0.45\textwidth]{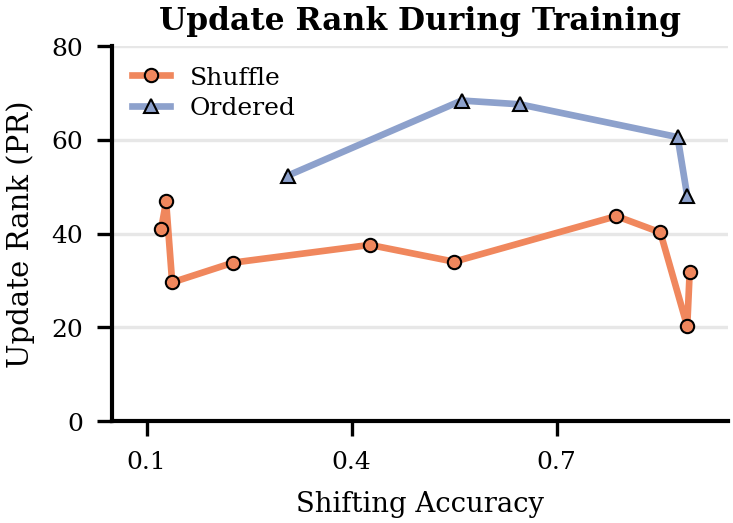}
    \caption{\textbf{Update Rank During Training.} We measure the effective rank (participation ratio; Appendix~\ref{app:pr}) of the per-fact training gradients on the last-block MLP output projection, against shifting-fact accuracy during training. \Shuffle's rank is already low before it fits the shifting facts. We probe \Ordered on its current time-period, and show only accuracies below $0.95$, since the gradients vanish at convergence.}
    \label{fig:updaterank}
\end{figure}

In \Cref{sec:dynamics}, we argue that \Shuffle learns shared structure early, before it memorizes
the individual facts. We test this by tracking the effective rank of the per-fact training gradients
as a function of how well the model fits the shifting facts (Figure~\ref{fig:updaterank}). A low rank
means that facts are updated along a few shared directions, while a high rank means that each fact
moves along its own direction. \Shuffle's gradient rank is already low (about $30$) while shifting
accuracy is near $0.1$, and stays between $30$ and $45$ as the facts are fit. \Ordered's gradients are
higher-rank at every level of fit it reaches (about $50$--$70$). This suggests that \Shuffle's shared
update directions form before the facts are memorized.

\section{Removing Within-Batch Gradient Conflict}
\label{app:pcgrad}

\begin{figure}[t]
    \centering
    \includegraphics[width=\textwidth]{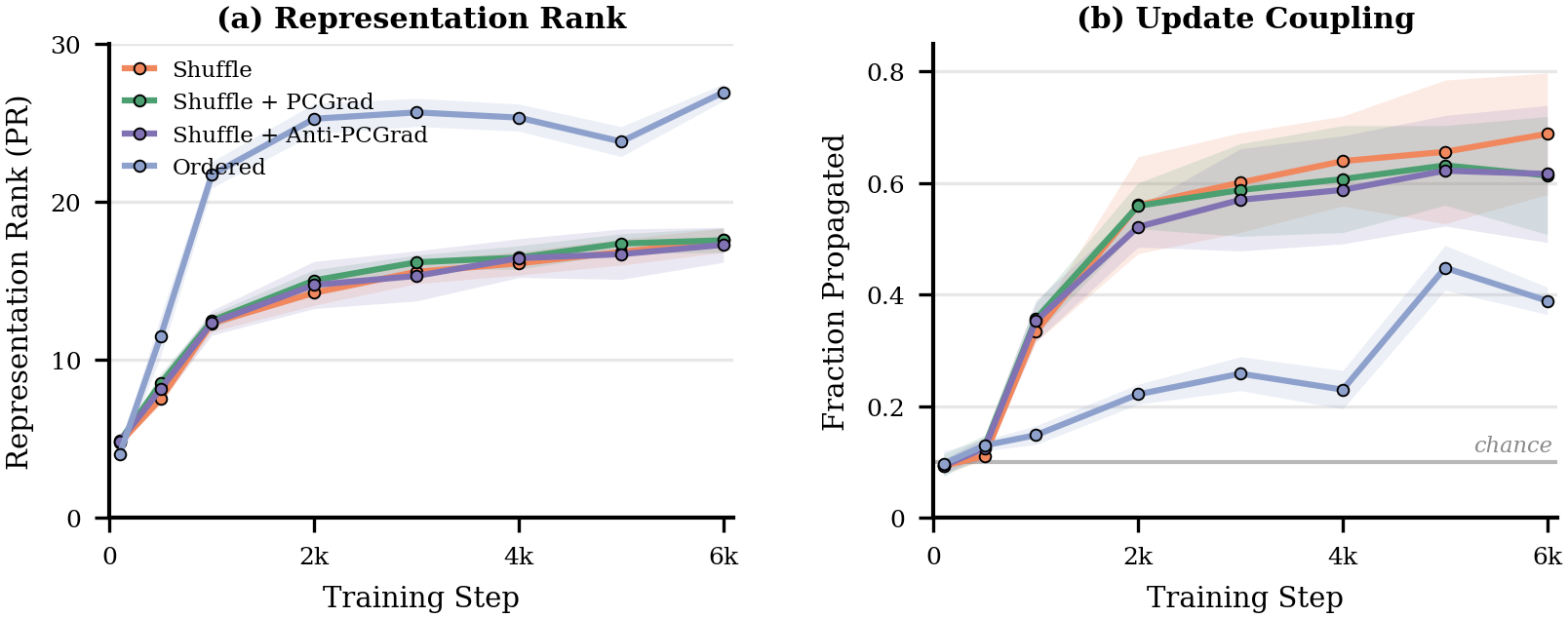}
    \caption{\textbf{PCGrad Does Not Change \Shuffle's Storage.} We measure \textbf{(a)} representation rank and \textbf{(b)} update coupling during training for standard \Shuffle, \Shuffle with PCGrad, which removes the conflicting component between per-time-period gradients, \Shuffle with Anti-PCGrad, which removes the agreeing component instead, and \Ordered. Lines show the mean over nine runs, and shading shows $\pm 1$ s.d.}
    \label{fig:pcgrad}
\end{figure}

When all time-periods are mixed, a shifting fact appears in the same batch with
different answers, so the gradients for these answers conflict. One hypothesis is that co-movement classes arise
from this conflict, since summing conflicting per-fact gradients could average them into a shared
direction. If so, removing the conflict should lead to fact-specific update directions, as in \Ordered. We test this with
PCGrad~\citep{yu2020gradientsurgerymultitasklearning}, which projects each per-time-period gradient onto the normal plane of
any gradient it conflicts with, and with an Anti-PCGrad variant that removes the agreeing component
instead.

Neither variant changes \Shuffle's storage (Figure~\ref{fig:pcgrad}). Across nine runs, both remain
low-rank and spread updates as much as standard \Shuffle, well above \Ordered. Conflict between
gradients in the same batch is therefore not required for co-movement classes. In
Appendix~\ref{app:phaselength}, we show that interference across batches is sufficient.

\section{What Produces Update Coupling}
\label{app:rulenoise}

We vary how shifting facts change across time-periods in the training data, and ask which regularities of that change lead \Shuffle to form co-movement classes. We separate two regularities that coincide in our main setting, co-movement and succession.

  \begin{figure}[t]
    \centering
    \includegraphics[width=\textwidth]{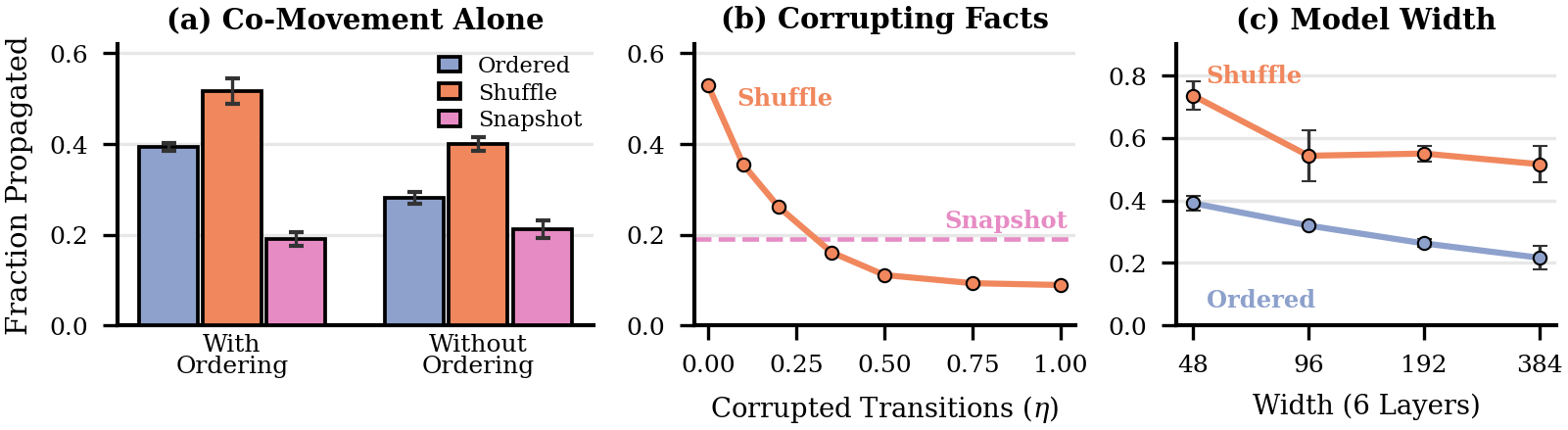}
    \caption{\textbf{What Produces Update Coupling.} We update half of the shifting facts and measure the fraction of untrained facts that move to their $\tau=T$ answer, in the smaller setting. \textbf{(a) Co-Movement Without Succession.} Coupling in our setting and in a variant without succession, where groups of facts jump together to random answers. \textbf{(b) Corrupting Facts.} \Shuffle's coupling as we replace a growing fraction $\eta$ of individual facts' transitions with random answers. \textbf{(c) Model Width.} Coupling across model sizes, with each model trained long enough to fit its data.}
    \label{fig:couplingablations}
  \end{figure}

\begin{figure}[h]
  \centering
  \includegraphics[width=0.55\textwidth]{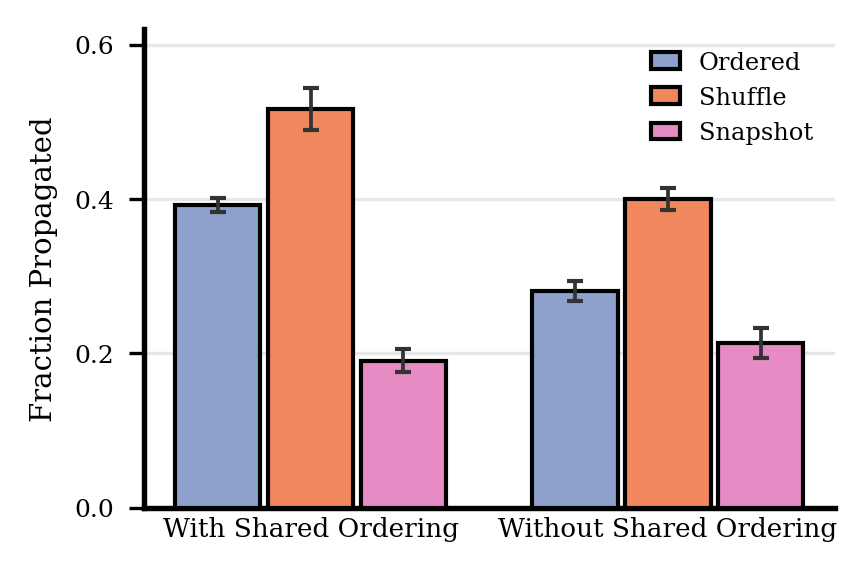}
  \caption{\textbf{Co-Movement Without Succession.} We update half of the shifting facts and measure the fraction of untrained facts that move to their $\tau=T$ answer, in the smaller setting with succession (left) and without it (right). Facts co-move in both settings. Without succession, groups of facts jump together to new, randomly chosen answers, and each group shares its current answer with one other group that then moves elsewhere. Mean $\pm$ standard error over three runs.}
  \label{fig:comove}
\end{figure}

\textbf{Co-Movement Without Succession.} In our main setting, facts that change together also share a succession, so we cannot tell which of the two produces update coupling. We separate them in the smaller setting by removing the succession while keeping co-movement. Each co-movement class now jumps in every time-period to a new, randomly chosen answer shared by all of its members, and the transition to the held-out time-period is always such a jump. Because co-moving facts also share their current answer, a model trained on a single time-period could carry an update to other facts with the same answer without observing any change. To remove this shortcut, we pair the groups within each relation so that both groups in a pair hold the same answer in the last training time-period, but have different histories and move to different answers in the held-out time-period. Facts that share a current answer then share their next answer only $37\%$ of the time, compared to $99\%$ with succession.

Figure~\ref{fig:comove} shows that without succession, \Shuffle carries the update to a fraction $0.40$ of untrained facts, compared to $0.28$ for \Ordered and $0.21$ for \Snapshot. Since a fact's current answer no longer identifies its group, this coupling cannot come from answer sharing alone. \Shuffle thus groups facts by how they have moved together even without succession, and \Ordered learns little of this structure. With succession, coupling rises in both models trained across time (\Shuffle $0.52$, \Ordered $0.39$) but not in \Snapshot ($0.19$), and \Shuffle's representation is lower-rank (rank $11$, compared to $20$ without succession). \Snapshot stays above chance because only pairs of groups share an answer, so the current answer is still partially informative.

\begin{figure}[h]
  \centering
  \includegraphics[width=\textwidth]{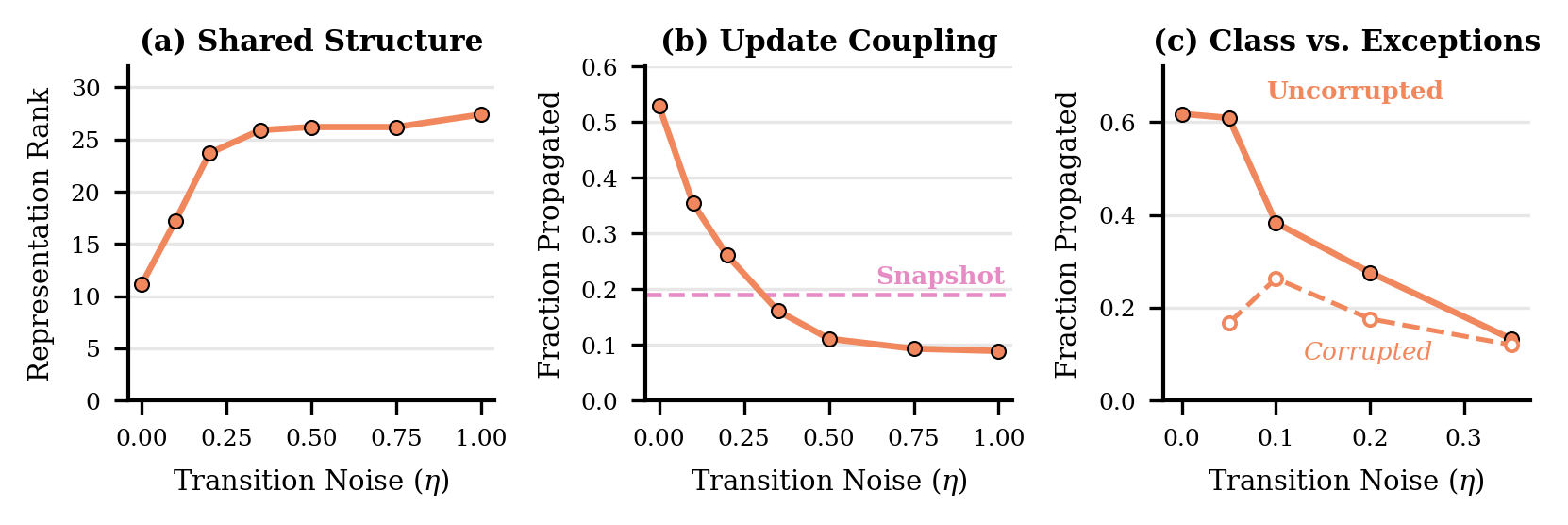}
  \caption{\textbf{Co-Movement Classes Require Facts to Change Together.} We replace a fraction $\eta$ of the shifting facts' training transitions with random answers from each fact's ring, and evaluate on the uncorrupted data. \textbf{(a) Representation Rank.} \Shuffle's rank rises steeply with $\eta$. \textbf{(b) Update Coupling.} We update half of the shifting facts and measure the fraction of untrained facts that move to their $\tau=T$ answer. \Shuffle's coupling falls to \Snapshot's level (dashed) and then close to chance as $\eta$ grows. \textbf{(c) Classes and Exceptions.} We measure \Shuffle's update coupling separately for facts whose transitions were never corrupted and for corrupted facts.}
  \label{fig:rulenoise}
\end{figure}

\textbf{Corrupting Individual Facts.} We next test how \Shuffle's storage responds when individual facts stop changing with their group. We use the smaller setting ($T=6$; 100 entities, rings of 10 answers, 6{,}000 training steps). We corrupt a fraction $\eta$ of shifting facts' training transitions by replacing the answer with a random answer from the fact's ring. The corruption is fixed for the run, constant facts are unaffected, and we evaluate on the uncorrupted data. Unlike the random-jump setting above, where all members of a group make the same jump, the corruption is applied to each fact independently, so a corrupted fact no longer moves with its group. We measure update coupling as in the main text, by updating half of the shifting facts ($p=0.5$) to their $\tau=T$ answer.

\textbf{Effect of Corruption.} As $\eta$ increases, \Shuffle's representation rank rises from 11 without noise to 24 at $\eta = 0.2$ and 27 at $\eta = 1$ (Figure~\ref{fig:rulenoise} (a)). Update coupling falls with it, from $0.53$ to \Snapshot's level ($0.19$) by $\eta \approx 0.35$, and to $0.09$, near chance, at $\eta = 1$ (Figure~\ref{fig:rulenoise} (b)). Together with the random-jump result, this suggests that mixing time-periods produces co-movement classes when facts change consistently together, whether or not they follow a succession. Coupling falls below \Snapshot at high noise because corrupted facts no longer move with any group and the model fits the uncorrupted data less well.

\textbf{Classes and Exceptions.} We measure update coupling separately for facts whose transitions were never corrupted and for corrupted facts (Figure~\ref{fig:rulenoise} (c)). At $\eta = 0.05$, never-corrupted facts keep the noise-free level of coupling ($0.61$ vs.\ $0.62$), while corrupted facts are stored as exceptions ($0.17$). At higher noise, coupling falls even among never-corrupted facts ($0.38$ at $\eta = 0.1$). Corrupting some members of a class degrades coupling for all of them, including members that still move together, so the class appears to be stored as shared structure.

\section{Interference Across Batches}
\label{app:phaselength}

PCGrad removes conflicting gradients within each batch but does not change \Shuffle's storage (Appendix~\ref{app:pcgrad}). Here, we test whether interference can instead act across batches. In the smaller setting ($T=6$; 100 entities, rings of 10 answers, 6{,}000 training steps), we train in chronological order but cycle through the training time-periods $\tau = 1, \dots, T-1$ several times, spending a fixed number of steps on each (the phase length; standard \Ordered makes a single pass with phase length $t_{\mathrm{phase}}=1{,}200$). Total training steps are held fixed, and every schedule ends on $\tau = T-1$. Phase lengths of $60$ and $12$ do not fit the training data (shifting accuracy below $0.3$), so we exclude them. Since each batch contains a single time-period, a fact's conflicting answers never share a batch. Shorter phases make these answers follow each other more closely.

\textbf{Shorter Phases.} Shortening the phase length from $t_{\mathrm{phase}}=1{,}200$ steps (standard \Ordered) to $600$ and $240$ steps raises update coupling from $0.39$ to $0.57$ and $0.65$, above \Shuffle's $0.52$. Representation rank falls from $27$ to $13$ (Figure~\ref{fig:trainingdynamics} (b)). Alternating time-periods between consecutive batches (a phase length of $1$) behaves like \Shuffle (coupling $0.48$, rank $10$). Interference between a fact's answers therefore does not require them to share a batch.

\textbf{Optimizer State.} Adam keeps running gradient statistics across steps, which could carry the interaction between batches. We repeat the sweep with plain SGD without momentum (learning rate $0.1$, $24{,}000$ steps so that all schedules fit), scaling the phase lengths to keep the same number of passes through the time-periods. Update coupling again rises, from $0.53$ for standard \Ordered (one pass) to $0.67$ with two passes and $0.89$ with five, above \Shuffle's $0.76$, and representation rank falls from $24$ to \Shuffle's level ($13$--$14$). Since plain SGD keeps no state between steps, this suggests that the interaction is carried by the weights. Updates spread more in both models under SGD than under Adam, so values should only be compared within an optimizer.

\section{Shuffled Start}
\label{app:shuffledstart}

\begin{figure}[h]
  \centering
  \includegraphics[width=0.325\textwidth]{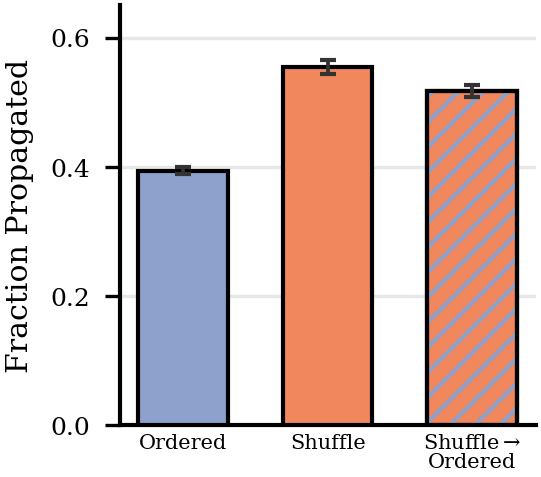}
  \caption{\textbf{Shuffled Start.} Update coupling at the end of training for \Ordered, \Shuffle, and a model trained on shuffled data for the first half of training and in chronological order for the second (\Shuffle{}$\rightarrow$\Ordered), in the smaller setting. Mean $\pm$ standard error over five runs.}
  \label{fig:shuffledstart}
\end{figure}

We test whether co-movement classes that form early in training persist through later chronological training. In the smaller setting ($T=6$; 100 entities, rings of 10 answers, 6{,}000 training steps), \Shuffle{}$\rightarrow$\Ordered trains on shuffled data from all training time-periods for the first $3{,}000$ steps and then in chronological order for the remaining $3{,}000$, spending $600$ steps on each time-period. At the end of training, its update coupling ($0.52$) stays close to that of \Shuffle ($0.55$) and well above that of \Ordered ($0.39$) (Figure~\ref{fig:shuffledstart}).

\section{Robustness to Model Size}
\label{app:sizesweep}

\begin{figure}[h]
  \centering
  \includegraphics[width=0.8\textwidth]{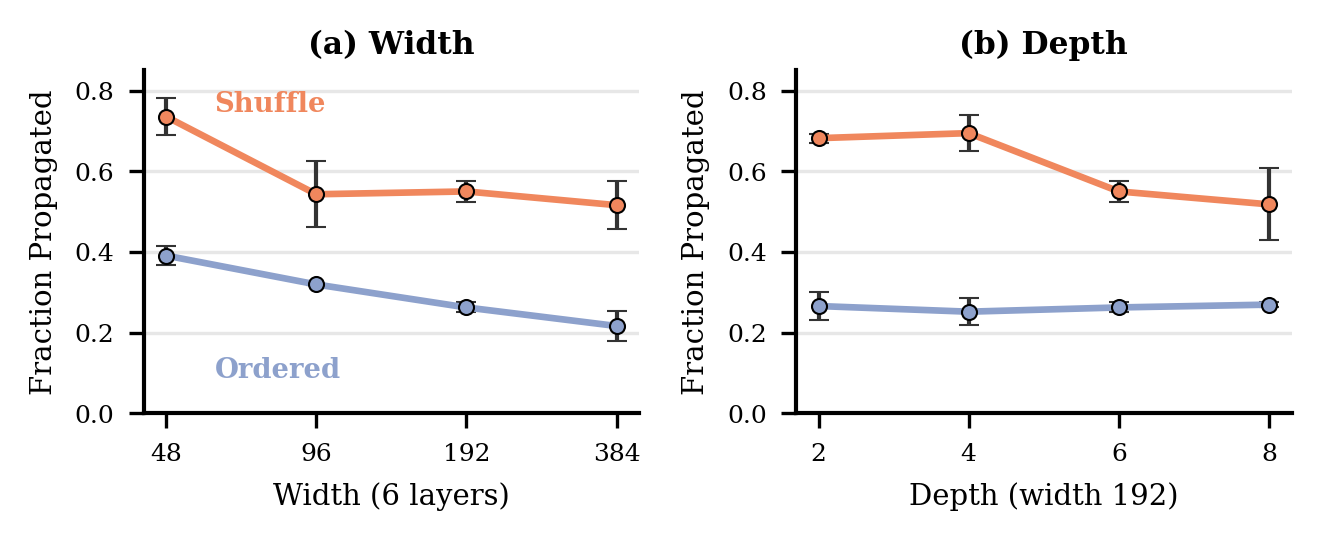}
  \caption{\textbf{Update Coupling Across Model Sizes.} We update half of the shifting facts and measure the fraction of untrained facts that move to their $\tau=T$ answer, for \Ordered and \Shuffle. We vary \textbf{(a)} the width at six layers and \textbf{(b)} the depth at a fixed width. All models fit the training data. Mean $\pm$ standard error over two runs.}
  \label{fig:sizesweep}
\end{figure}

We test whether the difference between \Ordered and \Shuffle depends on model size. In the smaller setting ($T=6$), we vary width from $48$ to $384$ at 6 layers and depth from $2$ to $8$ layers at width $192$. We train every model for $24{,}000$ steps so that all sizes fit the training data (shifting accuracy $\geq 0.98$). Updates spread more in \Shuffle than in \Ordered at every size, by $0.22$ to $0.44$ (Figure~\ref{fig:sizesweep}), and the gap does not close at the largest width ($0.52$ vs.\ $0.22$ at $10.8$M parameters). \Ordered's coupling is lower than in the main text because of the longer training budget, so we compare the two models at each size rather than with the main text. \Shuffle's representation rank is lower than \Ordered's at every size except the largest width, where the two are similar. We therefore use update coupling as the main measure across sizes.

\section{Participation Ratio}
\label{app:pr}

We measure how many directions a set of vectors spans with the participation ratio (PR). For vectors $x_1, \dots, x_n \in \mathbb{R}^{d}$ with second-moment matrix $M$, let $\lambda_1, \dots, \lambda_d \geq 0$ be the eigenvalues of $M$. The participation ratio is
\[
  \mathrm{PR} = \frac{\big(\sum_{i=1}^{d} \lambda_i\big)^2}{\sum_{i=1}^{d} \lambda_i^2}.
\]
It equals $1$ when all variation lies along a single direction and $k$ when the variation is spread equally over $k$ orthogonal directions, and it never exceeds the rank of $M$.

\textbf{Representation Rank.} For each shifting fact $f=(s,r) \in F_S$, we query the model with $s$, $r$, the token for the last training time-period $\tau=T-1$, and the answer marker. We take the hidden state $z_f \in \mathbb{R}^{d}$ at the answer marker that enters the MLP of the last block, after its layer normalization, where $d$ is the embedding dimension. The representation rank is the participation ratio of these hidden states after centering, with $M = \frac{1}{|F_S|}\sum_{f \in F_S} (z_f - \bar{z})(z_f - \bar{z})^\top$, where $\bar{z}$ is their mean.

\textbf{Update Rank.} For each shifting fact $f$, let $g_f$ be the gradient of the loss on $f$, with its answer in the queried time-period as the target, with respect to the weights of the output projection of the last block's MLP. The update rank (Appendix~\ref{app:updaterank}) is the participation ratio of these gradients without centering, with $M = \sum_{f \in F_S} \mathrm{vec}(g_f)\,\mathrm{vec}(g_f)^\top$. We compute the nonzero eigenvalues of $M$ from the Gram matrix $K_{ff'} = \langle g_f, g_{f'} \rangle$, which has the same nonzero eigenvalues.

\end{document}